\documentclass[10pt,twocolumn,letterpaper]{article}

\usepackage[pagenumbers]{cvpr} %

\newcommand{\ours}{DexFaith\xspace}

\DeclareMathOperator*{\argmin}{arg\,min}
\DeclareMathOperator*{\argmax}{arg\,max}
\DeclareMathOperator*{\median}{median}

\newcommand{\Kest}{K_{\mathrm{est}}}          %
\newcommand{\KF}{K_{F}}                       %
\newcommand{\Grec}{G^{\mathrm{rec}}}          %
\newcommand{\Ggt}{G^{\mathrm{gt}}}            %
\newcommand{\epsc}{\varepsilon_{c}}
\newcommand{\epsR}{\varepsilon_{R}}

\definecolor{cvprblue}{rgb}{0.21,0.49,0.74}
\usepackage[pagebackref,breaklinks,colorlinks,allcolors=cvprblue]{hyperref}

\def\confName{CVPR}
\def\confYear{2027}

\title{DexFaith: Faithful Dexterous Replay from Monocular Videos\\via Metric Anchoring and Replay Verification}

\author{Ruitong Tian \quad Xianyao Li \quad David Safin \quad Fang Xu \quad Jing Du\\
University of Florida}

\begin{document}
\twocolumn[{%
\renewcommand\twocolumn[1][]{#1}%
\maketitle
\vspace{-24pt}%

\begin{center}
  \centering
  \captionsetup{type=figure}
  \includegraphics[width=0.95\textwidth]{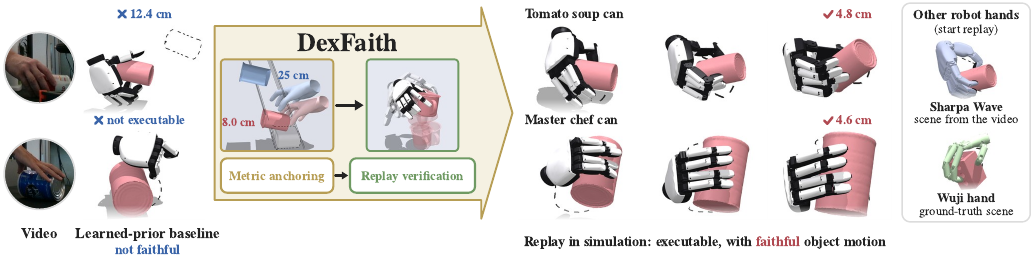}
  \captionof{figure}{\textbf{From a monocular video to a faithful replay on a dexterous robot hand.} Left: the learned-prior baseline leaves the soup can more than 10\,cm from the true object path and is not executable on the second can. Middle (two further clips): metric anchoring brings the reconstructed object (blue) to the anchored one (rose), from 25 to 8.0\,cm of the true object (dashed); replay verification returns one of nine candidate grasps. Right: replays of \ours; numbers: centroid error over the clip. Inset: start replays on two further hands (see supp.).}
  \label{fig:teaser}
\end{center}

}]
\begin{abstract}

Human videos are an abundant source of dexterous manipulation data, but converting them into robot demonstrations requires faithfully reproducing the observed interaction.
A replay of a reconstructed hand-object interaction can succeed in simulation without reproducing the original object motion.
To address this gap, we present \ours, a real-to-sim framework that transforms monocular RGB videos into faithful dexterous robot replays.
Our key insight is that image geometry should establish the metric scene, while simulated execution should resolve grasp uncertainty.
This follows from our finding that errors in relative hand-object pose affect executable and faithful replay together, whereas errors in metric scale can preserve executability while causing faithfulness to collapse.
\ours first anchors the scene in metric space using a corrected focal estimate and the silhouette of an object mesh.
It then executes a small set of candidate grasps with a dexterous robot hand and selects among them using simulation feedback.
The method requires only a few simulated replays per video and no policy training or ground-truth trajectories at inference.
We further introduce an evaluation protocol that measures executable and faithful replay separately.
Experiments on 224 DexYCB confirmation clips show that \ours doubles faithful success over a learned scene prior that receives the same grasp candidates, and matches an iterative simulation optimizer with a quarter of its replays.

\end{abstract}

\section{Introduction}\label{sec:intro}

A dexterous manipulation demonstration must specify how the hand moves and how the object responds.
Such data are commonly collected through teleoperation, wearable sensing, or motion capture, which require dedicated hardware or tie the data to a particular robot embodiment~\cite{maniptrans,videomanip}.
Human videos offer a more scalable source.
Recent models recover hand geometry, the pose of known objects, and scene geometry with camera parameters from a single view~\cite{wilor,foundationpose,moge2}, and recent systems refine these estimates in a physics simulator into robot trajectories~\cite{spider,doasido,omnihoi}.

Yet a replay that succeeds in simulation is not necessarily faithful to the source video.
Current transfer methods treat the recovered motion as the reference to be executed: they train policies from reconstructed hand-object trajectories~\cite{videomanip,dexman} or refine the robot motion toward a supplied reference in simulation~\cite{spider,omnihoi}.
These methods improve physical feasibility relative to the supplied reference, but they do not establish that the reference is metrically correct.

Single-image reconstruction is ambiguous in absolute scale, and different focal lengths and object distances can produce similar image evidence~\cite{metric3dv2,moge}.
OmniHOI reports a case in which a monocular geometry model interprets a $24^\circ$ telephoto lens as $42^\circ$ to $52^\circ$, placing the reconstructed scene at roughly half its true distance~\cite{omnihoi}.
If the hand and object share the same metric error, an optimizer that only tracks their reconstructed motion receives no independent signal that the complete interaction is displaced or rescaled.

Grasp transfer introduces a separate source of uncertainty.
Contact regions are partly hidden by mutual hand-object occlusion, and human and robot hands differ in kinematic structure, scale, and reachable contact configurations~\cite{hold,maniptrans,doasido}, so direct pose retargeting can yield invalid grasps even when the scene is accurate~\cite{maniptrans,spider}.

We separate these two sources of error through controlled perturbation experiments.
Errors in relative hand-object pose affect contact and therefore affect executable and faithful replay together.
In contrast, focal-length and depth errors can preserve execution relative to the reconstructed trajectory while destroying agreement with the original interaction.
When we scale the depth of a ground-truth scene by 1.16, corresponding to a focal-length error of 16\%, 71.9\% of 64 replays satisfy the reconstruction-referenced success criterion, while only 1.6\% remain faithful to ground truth.
On our confirmation clips, SPIDER satisfies the success rule of its released evaluation script on up to 58.5\% of clips but is faithful on at most 3.1\%.

This analysis motivates \ours (\cref{fig:teaser}), a training-free framework that assigns each uncertainty to the evidence that can expose it.
\ours first anchors the reconstruction in a metric camera frame: it applies one fixed correction to the focal length estimated from the image and uses the silhouette of the metric object mesh to recover object depth.
The correction is estimated once on development clips and then fixed; the nominal focal length from the camera's datasheet can replace it.
The hand is then translated to its image evidence, and a rigid wrist-object relation recovers object motion after contact.
On the anchored scene, \ours executes up to nine candidate robot grasps and returns one replay: the first candidate if it is executable, otherwise the one with the smallest deviation from the anchored interaction.

We evaluate \ours on DexYCB~\cite{dexycb}, which provides metric ground-truth object trajectories.
On a confirmation set of 224 clips evaluated once after the method and tests were fixed, \ours reaches 33.5\% faithful success, compared with 12.9\% for a baseline that replaces metric anchoring with a learned scene prior and 16.5\% when that baseline receives the same nine grasp candidates.
\ours also reaches with nine verification replays the result obtained by an iterative simulation optimizer with 36 replays.
Removing the focal correction changes executable success only from 42.9\% to 41.5\%, while faithful success decreases from 33.5\% to 21.0\%.

Our contributions are threefold.
First, we introduce \ours, a training-free framework in which image geometry anchors metric scale and depth before simulation, and simulated execution then selects only the robot grasp.
Second, we provide controlled evidence that simulated execution exposes relative hand-object errors but does not expose shared errors in metric scale and depth, the latter across two datasets and five robot hand models.
Third, we introduce an evaluation protocol that reports executable and faithful replay separately, with faithful replay measured against unaligned ground truth in the metric camera frame.

\begin{figure*}[t]
  \centering
  \includegraphics[width=\linewidth]{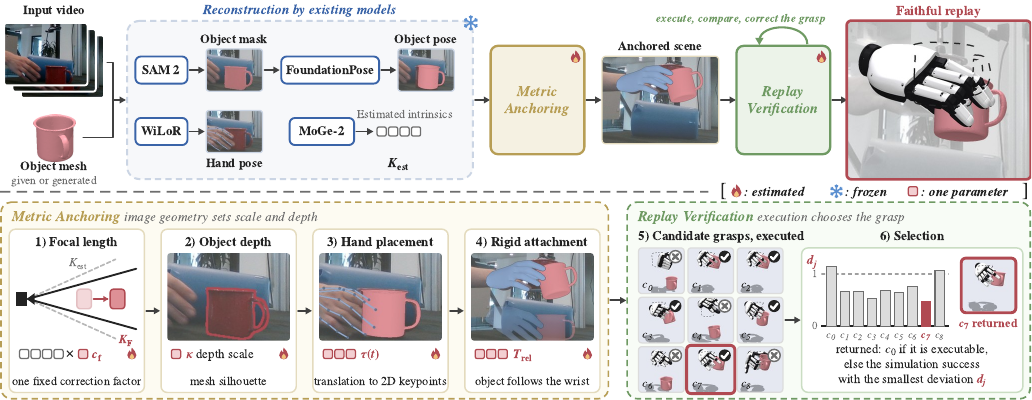}
  \caption{\textbf{Overview of \ours.} Top: existing models recover object, hand and camera from the video, with the object mesh given or generated~\cite{sam3d}, and the two stages turn them into a faithful replay. Bottom left: metric anchoring (\cref{eq:focal,eq:depth,eq:hand,eq:rigid}). Bottom right: replay verification executes up to nine candidate grasps (overlaid; solid: the returned one) and returns the first candidate $c_0$ if it is executable, otherwise the simulation success with the smallest deviation $d_j$ (\cref{eq:deviation}; dashed line: the tolerance).}
  \label{fig:overview}
\end{figure*}

\section{Related work}\label{sec:related}

\textbf{Dexterous manipulation from human videos.}
Learning dexterous manipulation from human demonstrations provides a direct route for transferring human skills to robotic hands~\cite{vividex,video2sim2real,egoengine,human2sim2robot,deximit,dexmv,dexagent,exobridge}.
Recent methods reconstruct human hand-object motion from monocular videos and convert it into robot trajectories, datasets, or policies: VideoManip~\cite{videomanip} and DexMan~\cite{dexman} train policies to track reconstructed interactions, while C2Dex~\cite{c2dex} and PKDA~\cite{pkda} learn residual corrections for retargeted motions.
These methods improve physical execution, but they continue to treat the reconstructed interaction as a fixed reference, which becomes unreliable when the hand, object, and camera estimates share the same geometric error.
\ours instead treats reference construction as part of the transfer problem: it first grounds the reconstructed interaction in a metric scene and then produces the robot replay from it.

\textbf{Monocular hand-object reconstruction and metric grounding.}
Monocular hand-object reconstruction recovers hand geometry, object geometry, pose, and interaction from a single image or video~\cite{hold,claytostone,easyhoi,hamer,wilor,mano,foundationpose,openchoir}: known object models support accurate 6-DoF tracking~\cite{foundationpose}, template-free methods such as HOLD~\cite{hold} and Open-CHOIR~\cite{openchoir} recover both hand and object geometry, and recent monocular models further estimate depth and camera intrinsics~\cite{depthpro,metric3dv2,perspectivefields,unidepth,geocalib,moge2,depthanythingv2}; some methods also refine the reconstruction using contact and physical constraints~\cite{stablegrasp,deepsimho,stabilitycontact}.
For robot transfer, plausible relative geometry is not sufficient because the complete interaction must also be placed in a metric camera frame.
Do as I Do scales object translation using the reconstructed hand, while DexMan scales video depth using hand size~\cite{dexman,doasido}.
The contemporaneous OmniHOI defines a scene unit from the reconstructed hand and identifies metric scale estimation as a remaining limitation~\cite{omnihoi}.
ArtHOI estimates the scale and pose of a generated object mesh through rendered silhouette agreement under estimated depth and intrinsics~\cite{arthoi}.
GALATEA anchors scene depth using a stereo measurement of the first frame~\cite{galatea}, while the contemporaneous EgoMatrix prioritizes relative hand-object geometry and contact over exact metric scene recovery~\cite{egomatrix}.
\ours makes metric grounding an explicit interface between reconstruction and robot transfer: it recovers depth from the silhouette of a metric object mesh under a corrected focal estimate and measures the effect on replay faithfulness.

\textbf{Physics-based motion transfer and replay verification.}
Kinematic retargeting maps human keypoints or joint states to robot commands~\cite{anyteleop,unidex}, while contact-aware methods additionally preserve interaction constraints~\cite{card,omnihoi,c2dex}.
Physics-based approaches further refine robot motion through reinforcement learning, sampling, or differentiable simulation~\cite{adadextrack,graspandlift,dgrasp,dextrack,dexmachina,physhoi,artigrasp}: ManipTrans~\cite{maniptrans} and SPIDER~\cite{spider} track motion-capture references with a learned policy and with sampling-based refinement, OmniHOI~\cite{omnihoi} and Do as I Do~\cite{doasido} extend simulation-based refinement to references reconstructed from monocular videos, and the contemporaneous DexForge~\cite{dexforge} computes trajectory corrections through a differentiable simulator.
Among recent policy-learning methods, OATH~\cite{oath} and FlashDexRetarget~\cite{flashdexretarget} train one policy for many motion-capture trajectories from hand-object datasets, while CHORD~\cite{chord} and REGRIND~\cite{regrind} train one policy per demonstration, using demonstrations from motion-capture datasets and their own captures.
Across these methods, simulation is used to make the robotic hand and object follow a supplied reference more accurately, and success is measured by object position and rotation errors relative to that reference in SPIDER and Do as I Do, to ground truth after rigid alignment in OmniHOI, and to ground truth on 45 DexYCB clips in C2Dex.
\ours changes the role of simulation: image geometry first anchors the scale and depth of the interaction, and simulation then verifies a small set of candidate grasps under a fixed replay budget.
We accordingly report executable replay against the reconstruction and faithful replay against unaligned ground truth in the metric camera frame.

\section{Method}\label{sec:method}

\ours consists of metric anchoring and replay verification (\cref{fig:overview}).
Metric anchoring uses a corrected focal estimate and image geometry to establish the scene reference (\cref{sec:anchoring}).
Replay verification then evaluates candidate robot grasps through simulated execution against the anchored object trajectory (\cref{sec:verification}).

\subsection{Problem formulation}\label{sec:setting}

Given a monocular RGB video of a human hand manipulating a rigid object and the corresponding object mesh, our goal is to generate a dexterous robot hand trajectory that lifts and holds the object while reproducing its demonstrated motion in a physics simulator.
We define a \emph{replay} as a complete run of the simulated executor on one candidate grasp.
The focal length is estimated from the video and adjusted by one fixed correction factor (\cref{eq:focal}); inference requires no ground truth.

\textbf{Replay outcomes.}
We distinguish consistency with the reconstructed reference from agreement with the demonstrated motion.
Let $X(t)$, $\Grec(t)$, and $\Ggt(t)$ denote the simulated, reconstructed, and ground-truth object poses in the metric camera frame.
For a reference $G$, we measure the root-mean-square centroid distance $e_c(X,G)$ and the mean geodesic rotation angle $e_R(X,G)$ over all frames.
A replay is \emph{executable} if it follows its reconstruction,
\begin{equation}
  e_c(X,\Grec) < \epsc \quad\text{and}\quad e_R(X,\Grec) < \epsR ,
  \label{eq:executable}
\end{equation}
and \emph{faithful} if it follows the ground-truth trajectory,
\begin{equation}
  e_c(X,\Ggt) < \epsc \quad\text{and}\quad e_R(X,\Ggt) < \epsR .
  \label{eq:faithful}
\end{equation}
Both outcomes also require a contact check, a penetration bound of 5 mm at every replay step, and a lift-and-hold check defined relative to the corresponding reference; the 5 mm bound follows grasp synthesis~\cite{dexgraspnet,ugg,dex1b}, and the other checks are in the supplementary material.
We use $(\epsc,\epsR) = (10\,\text{cm}, 0.5\,\text{rad})$, consistent with related work (\cref{sec:related}), and additionally report faithful replays at $(3\,\text{cm}, 30^\circ)$, in short at 3 cm.
Trajectories are compared directly in the camera frame without alignment, so errors in scale and depth contribute to the evaluation.
Executability can therefore be assessed from the reconstructed reference at inference, while faithfulness requires ground truth.

\subsection{Metric anchoring}\label{sec:anchoring}

Focal length, object depth, and hand placement are coupled through perspective projection.
We therefore first correct the camera model, then refine the object and hand positions under the corrected intrinsics; after contact, we use the wrist motion to constrain the object trajectory.
The inputs are estimated intrinsics $\Kest$, a recovered hand, and the tracked pose $T_{co}(t)$ of the object mesh (models in \cref{sec:experiments}).

\textbf{Focal length.}
A systematic bias in the estimated focal length affects the recovered scene depth, as reported for a telephoto lens in OmniHOI~\cite{omnihoi}.
To compensate, we estimate one correction factor per camera family, the focal factor $c_f$, from development clips with known focal lengths,
\begin{equation}
  c_f = \median_{i \in \mathcal{D}_{\mathrm{fit}}} \frac{f_i^{\mathrm{true}}}{f_i^{\mathrm{est}}} ,
  \qquad
  \KF = \begin{pmatrix} c_f f_x & \gamma & c_x \\ 0 & c_f f_y & c_y \\ 0 & 0 & 1 \end{pmatrix},
  \label{eq:focal}
\end{equation}
where $f_x, f_y, \gamma, c_x, c_y$ are the entries of $\Kest$ and $\mathcal{D}_{\mathrm{fit}}$ contains the development clips of the camera family; $c_f = 1$ when the correction is disabled.
This factor is the only fitted quantity of metric anchoring.

\textbf{Object depth.}
With the corrected camera model fixed, the metric size of the mesh and the observed silhouette determine the object depth~\cite{hasson21}.
We retain the tracked orientation and optimize a scalar $\kappa$ that moves the object along its camera ray.
To limit hand occlusion, we compare the rendered silhouette $S_t(\kappa)$ with the object mask $M_t$ over the frames $\mathcal{T}_{\mathrm{pre}}$ before contact and outside the hand region $H_t$:
\begin{equation}
  \kappa^\star = \argmax_{\kappa \in [0.8,\,1.3]} \;
  \frac{1}{|\mathcal{T}_{\mathrm{pre}}|} \sum_{t \in \mathcal{T}_{\mathrm{pre}}}
  \frac{\left| (S_t(\kappa) \cap M_t) \setminus H_t \right|}{\left| (S_t(\kappa) \cup M_t) \setminus H_t \right|} .
  \label{eq:depth}
\end{equation}
The scale is applied across the clip, giving the track $\hat{T}(t)$.

\textbf{Hand placement.}
The recovered hand must also be placed consistently under $\KF$.
We keep its recovered geometry and estimate a per-frame translation that aligns the projections of its joints $J_i(t)$ with the observed 2D keypoints $u_i(t)$,
\begin{equation}
  \boldsymbol{\tau}(t) = \argmin_{\boldsymbol{\tau} \in \mathbb{R}^3} \sum_{i=1}^{21}
  \left\| \Pi_{\KF}\!\left( J_i(t) + \boldsymbol{\tau} \right) - u_i(t) \right\|^2_{\mathrm{alg}} ,
  \label{eq:hand}
\end{equation}
where $\|\cdot\|_{\mathrm{alg}}$ is the linearized projection residual, which admits a closed-form solution; AGILE~\cite{agile} fits the same translation under estimated intrinsics.

\textbf{Rigid attachment after contact.}
Once the hand closes around the object, occlusion can cause the independently estimated object track to drift relative to the wrist.
We therefore impose a fixed relative pose between the object and the wrist on the reconstructed trajectory after contact.
With $t_p$ the contact onset and $W(t)$ the wrist pose, we estimate the relative object pose $T_{\mathrm{rel}}$ as the medoid over the five frames around $t_p$, and the object reference becomes
\begin{equation}
  \Grec(t) = \tilde{T}(t) =
  \begin{cases}
    W(t)\, T_{\mathrm{rel}} & t \ge t_p , \\
    \hat{T}(t) & t < t_p .
  \end{cases}
  \label{eq:rigid}
\end{equation}
VideoManip~\cite{videomanip} and DexImit~\cite{deximit} use such a fixed pose for the robot after grasping; we apply it to the reconstruction.

\subsection{Replay verification}\label{sec:verification}

The anchored reconstruction provides a target object motion, but its human grasp may be difficult to transfer because contact is occluded and the robot hand differs in shape~\cite{doasido}.
We therefore keep the reconstructed grasp as the first candidate and generate alternatives with different robot contacts.
All candidates share the anchored object trajectory, so their executions are compared against a common reference.

\textbf{Candidate grasps.}
We obtain the initial candidate $c_0$ by refining the anchored human grasp with ContactOpt~\cite{contactopt}.
To accommodate alternative contact configurations, we synthesize up to eight additional candidates for the robot hand: we sample 256 wrist poses within 6 cm and $45^\circ$ of the wrist pose at contact onset, close the fingers until contact, and retain samples in which the thumb and at least two other fingers contact the object with at most 2 mm of penetration.
We rank them by grasp quality and keep a diverse subset by contact fingers, position, and orientation.

\textbf{Execution and refinement.}
Retargeting specifies the robot motion, but the resulting object trajectory depends on contact dynamics.
We therefore execute each candidate in MuJoCo~\cite{mujoco} and refine it using the simulated object motion.
We use the vendor model of the XHand~\cite{xhand} as a floating hand with 12 joints under position control.
The wrist targets follow a rigid mapping of the reconstructed human wrist trajectory and are tracked through bounded forces and torques.
For each human finger that contacts the object, inverse kinematics guides the corresponding robot finger toward the nearest object surface point at contact onset.
The executor first runs the retargeted trajectory in open loop; if the object does not follow the anchored reference, it adjusts the wrist offset and finger closure, then refines the wrist and finger targets through sampling.
A replay is a \emph{simulation success} if the executor accepts one of its attempts.
Acceptance requires stable simulation, compliance with the executor bounds on penetration and wrist force, no assisting constraint, and object tracking within 10 cm and 0.5 rad of the reconstructed trajectory; lifting is not required.
Each replay returns the object trajectory $X_j(t)$ and costs a median of about 400 rollout equivalents (simulated frames relative to one full rollout), about 2,000 per clip.

\textbf{Selection.}
Candidates that succeed in simulation can still differ in how closely they reproduce the reference motion.
We therefore score each replay by its deviation from the anchored object trajectory, normalized by the tolerance,
\begin{equation}
  d_j = \max\!\left( \frac{e_c(X_j, \Grec)}{10\,\text{cm}},\; \frac{e_R(X_j, \Grec)}{0.5\,\text{rad}} \right) .
  \label{eq:deviation}
\end{equation}
The initial grasp retains priority: if the replay of $c_0$ is executable (\cref{eq:executable}), we return it.
Otherwise, we select the simulation success with the lowest $d_j$, which yields faithful replays more often than choosing the first successful candidate (\cref{sec:experiments}); if none succeeds, we return the replay of $c_0$ (\cref{fig:overview}, bottom right).
The score follows the tracking objective used for refinement in simulation~\cite{omnihoi}, applied here to candidate selection in the anchored scene; it contains no image term and requires no ground truth.

\section{Experiments}\label{sec:experiments}

We evaluate whether metric scene anchoring improves faithful replay under a fixed candidate budget.

\subsection{Experimental setup}\label{sec:exp-setup}

\textbf{Datasets and protocol.}
Unless otherwise stated, we use DexYCB~\cite{dexycb}, which provides ground-truth hand and object poses for tabletop manipulation; all experiments use published datasets, with no additional human data collection.
We use 64 development clips for all design choices in \ours, including the focal factor.
We evaluate 224 additional confirmation clips once, after fixing the method, evaluation criteria, and statistical comparisons.

\textbf{Implementation and baselines.}
The reconstruction pipeline uses SAM 2~\cite{sam2} for object segmentation, MoGe-2~\cite{moge2} for camera intrinsics, WiLoR~\cite{wilor} for hand estimation, and FoundationPose~\cite{foundationpose} for object pose estimation.
Our controlled baseline, the \emph{learned-prior baseline}, replaces metric anchoring with a learned prior that corrects camera scale, object and hand depth along the camera ray, and object symmetry flips.
It shares the reconstruction models, contact refinement, candidate generation, executor, and selection procedure with \ours.
The prior is trained on ground-truth corrections from both the development and confirmation clips through folds grouped by subject, so each clip is reconstructed by a model trained without data from its subject (see supp.).

We define the \emph{start replay} as the replay of the first candidate grasp.
For the learned-prior baseline, this result follows a search over the uncorrected scene and up to six scenes sampled from the prior.
Unless otherwise stated, the controlled comparisons use the same simulator, robot hand, evaluation criteria, and a budget of up to nine candidate grasps.
The \emph{true scene}, built from the ground-truth poses, provides a diagnostic reference for performance with accurate reconstruction under the same executor.

\textbf{Metrics.}
We report executable and faithful success rates using the criteria in \cref{sec:setting}.
Faithful success is evaluated at 10 cm and at 3 cm; unless specified otherwise, it refers to the 10 cm threshold without trajectory alignment.
Comparisons are paired by clip and assessed using the exact two-sided McNemar test~\cite{mcnemar}.
We specify two primary comparisons on the confirmation set, against the start replay of the learned-prior baseline and against that baseline with nine candidates and the same selection, with Holm correction at $\alpha = 0.05$ (paired counts in the supplementary material).

\begin{table}[t]
  \caption{Faithful success rate on the confirmation ($n = 224$) and development ($n = 64$) sets. Cand.: candidate grasps replayed (optimizer: replays of its search). Development: focal factor fitted on the other half of the clips ($\dagger$: on all 64).}
  \label{tab:main}
  \centering
  \footnotesize
  \setlength{\tabcolsep}{3pt}
  \begin{tabular}{@{}lccccc@{}}
    \toprule
          &         & \multicolumn{2}{c}{Confirmation} & \multicolumn{2}{c}{Development} \\
    Scene & Cand. & 10\,cm & 3\,cm & 10\,cm & 3\,cm \\
    \midrule
    Learned prior               & 1 & 12.9\% & 0.0\% & 6.3\% & 0.0\% \\
    Learned prior               & 9 & 16.5\% & 0.0\% & 17.2\% & 0.0\% \\
    Anchored scene              & 1 & 22.3\% & 0.9\% & 12.5\% & 4.7\% \\
    \ours                       & 9 & 33.5\% & 2.7\% & 28.1\% & 4.7\% \\
    \ours, no focal factor      & 9 & 21.0\% & 0.4\% & 26.6\% & 0.0\% \\
    \ours, datasheet focal      & 9 & 34.4\% & 4.9\% & 29.7\% & 4.7\% \\
    \midrule
    Optimizer                   & 9 & 28.6\% & 0.9\% & 17.2\% & 3.1\% \\
    Optimizer                   & 36 & 33.0\% & 3.6\% & 29.7\% & 3.1\% \\
    \midrule
    Anchored scene$^\dagger$    & 1 & --   & --   & 15.6\% & 0.0\% \\
    \ours$^\dagger$             & 9 & --   & --   & 29.7\% & 0.0\% \\
    True scene                  & 1 & --   & --   & 53.1\% & 21.9\% \\
    True scene                  & 9 & --   & --   & 90.6\% & 46.9\% \\
    \bottomrule
  \end{tabular}
\end{table}

\subsection{Comparison with alternative methods}\label{sec:exp-comparison}

\begin{figure*}[t]
  \centering
  \includegraphics[width=\linewidth]{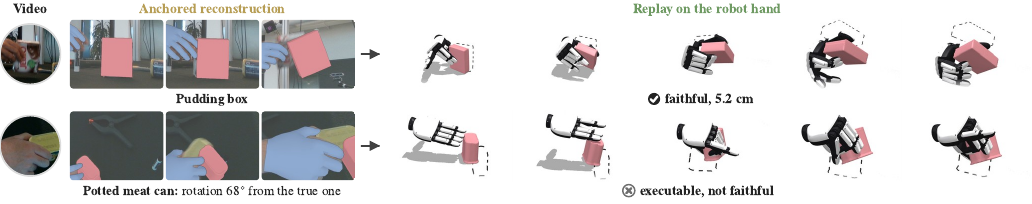}
  \caption{\textbf{From the anchored reconstruction to the replay} on two development clips; the dashed outline is the true object pose. Top: the anchored scene is within the tolerance and the replay is faithful. Bottom: the rotation of the reconstructed can is $68^\circ$ from the true one; the replay follows the reconstruction and is executable, but it is not faithful. Replays are rendered from a three-quarter view.}
  \label{fig:qualitative}
\end{figure*}

\textbf{Main results.}
As shown in \cref{tab:main}, on the 224 confirmation clips \ours achieves 33.5\% faithful success, compared with 12.9\% for the start replay of the learned-prior baseline and 16.5\% for its variant with nine candidates.
The paired comparisons yield 53 gains and 7 losses against the former and 48 gains and 10 losses against the latter, and both improvements remain significant after the Holm correction (adjusted $p = 1.5 \times 10^{-9}$ and $4.5 \times 10^{-7}$).
At 3 cm, \ours achieves 2.7\%, while both baseline variants achieve 0.0\%.
Relative to the baseline with nine candidates, the median object position error decreases from 11.4 to 7.7 cm, with no systematic change in orientation error (examples in \cref{fig:teaser} and \cref{fig:qualitative}).
Anchoring also makes an executable replay more likely to be faithful: 37.2\% of the executable replays of the baseline with nine candidates are faithful, against 55.2\% of those of \ours.
Thus, with candidate generation and selection held fixed, the anchored scene doubles the faithful success rate.

\begin{table}[t]
  \caption{Comparison with existing transfer methods on the confirmation set ($n = 224$). Own: success rule of SPIDER's released script; Exec.: executable; Faithful: at 10\,cm and at 3\,cm.}
  \label{tab:existing}
  \centering
  \footnotesize
  \setlength{\tabcolsep}{3.5pt}
  \begin{tabular}{@{}llcccc@{}}
    \toprule
    Method & Scene & Own & Exec. & \multicolumn{2}{c}{Faithful} \\
           &       &     &       & 10\,cm & 3\,cm \\
    \midrule
    Kinematic~\cite{anyteleop} & learned prior & -- & 0.0\% & 0.0\% & 0.0\% \\
    Kinematic~\cite{anyteleop} & anchored & -- & 0.9\% & 0.4\% & 0.0\% \\
    SPIDER~\cite{spider} & learned prior & 33.0\% & 0.9\% & 0.4\% & 0.0\% \\
    SPIDER~\cite{spider} & anchored & 58.5\% & 8.0\% & 3.1\% & 0.9\% \\
    \midrule
    Learned prior & learned prior & -- & 34.8\% & 16.5\% & 0.0\% \\
    \ours & anchored & -- & 42.9\% & \textbf{33.5\%} & \textbf{2.7\%} \\
    \bottomrule
  \end{tabular}
\end{table}

\textbf{Existing transfer methods.}
We evaluate SPIDER~\cite{spider}, which underlies the released retargeting implementation of Do as I Do~\cite{doasidocode}, and kinematic retargeting~\cite{anyteleop} on the confirmation clips.
Each method uses both the learned-prior and anchored scenes, and all replays are evaluated against ground truth using the same criteria.
As shown in \cref{tab:existing}, SPIDER achieves at most 3.1\% faithful success and kinematic retargeting at most 0.4\%, compared with 33.5\% for \ours.
The released SPIDER benchmark instead considers a replay successful when the object rises by 10 cm and ends within 10 cm of its reference, yielding success rates of up to 58.5\%.
On anchored scenes, SPIDER and \ours have similar object-tracking pass rates of 39.3\% and 39.7\%; their lift-and-hold rates are 25.4\% and 54.9\%, and their physical-check pass rates are 39.7\% and 99.1\%.
Similar tracking can thus coexist with large differences in physical validity and faithful success.

\begin{table}[t]
  \caption{Comparison on the development set ($n = 64$) with the inputs of each run. Cam.: estimated, fitted, datasheet or dataset intrinsics; Obj.: known or generated model. Lower rows: rotation scored after first-frame alignment, all else unchanged.}
  \label{tab:premise}
  \centering
  \footnotesize
  \setlength{\tabcolsep}{3.2pt}
  \begin{tabular}{@{}lccccc@{}}
    \toprule
    Method & Cam. & Obj. & MoCap & Exec. & Faithful \\
    \midrule
    VideoManip~\cite{videomanip} & est. & known & -- & 0.0\% & 0.0\% \\
    SPIDER~\cite{spider}, nine runs & fit & known & -- & 9.4\% & 4.7\% \\
    ManipTrans~\cite{maniptrans} & data & known & \checkmark & 7.8\% & 7.8\% \\
    \quad + low-pass filter & data & known & \checkmark & 25.0\% & 25.0\% \\
    \ours, true scene & data & known & \checkmark & 90.6\% & 90.6\% \\
    \ours, estimated focal & est. & known & -- & 40.6\% & 31.3\% \\
    \ours, datasheet focal & sheet & known & -- & 43.8\% & 29.7\% \\
    \ours & fit & known & -- & 51.6\% & 28.1\% \\
    \midrule
    \ours, estimated focal & est. & gen. & -- & 42.2\% & 28.1\% \\
    \ours, datasheet focal & sheet & gen. & -- & 40.6\% & 29.7\% \\
    \ours & fit & gen. & -- & 43.8\% & 28.1\% \\
    \ours & fit & known & -- & 51.6\% & 37.5\% \\
    \bottomrule
  \end{tabular}
\end{table}

\textbf{Comparisons under different inputs.}
In \cref{tab:premise}, we compare methods on the development set and document the inputs and adaptations used in each run.
The released stages of VideoManip~\cite{videomanip}, supplied with the object model and followed by kinematic retargeting on our executor, produce no executable replay.
On the true scenes, built from the motion capture of the dataset, ManipTrans~\cite{maniptrans} with a low-pass filtered reference hand track achieves 25.0\% faithful success, and \ours achieves 90.6\% on the same scenes.
SPIDER with nine runs on anchored scenes achieves 4.7\%, compared with 28.1\% for \ours.
In a pilot on 11 development clips, Do as I Do~\cite{doasido}, run with its released code and configuration (deviations in the supplementary material) on its own object mesh and camera estimate, returns a trajectory on 6 clips and tracks the object faithfully on 1; \ours is faithful on 4.
On those 6 clips, its object lies $1.6^{\circ}$ from the true viewing ray but at 0.88 of the true depth, with a median position error of 12.5 cm.
Replacing the fitted focal factor with a focal length estimated from the videos~\cite{geocalib} or obtained from the camera datasheet gives \ours rates of 31.3\% and 29.7\%, respectively.
For the generated-mesh comparison, rotation is evaluated after alignment at the first frame, with all other criteria unchanged; under this convention, \ours achieves 37.5\% with the known object model and 28.1\% with a mesh generated from the video~\cite{sam3d}; replacing the fitted factor as well, by the estimated focal length or the datasheet value, gives 28.1\% and 29.7\%.

\begin{table}[t]
  \caption{Ablation of metric anchoring (development set, $n = 64$, nine candidates). Focal: focal factor; Rigid: rigid attachment; Within: scenes inside the tolerance; Err.: median position error of the returned replay; $\le$5\,cm: faithful at 5\,cm, no rotation bound.}
  \label{tab:ablation}
  \centering
  \footnotesize
  \setlength{\tabcolsep}{3pt}
  \begin{tabular}{@{}cccccccc@{}}
    \toprule
    Focal & Rigid & Within & Exec. & \multicolumn{2}{c}{Faithful} & Err. & $\le$5\,cm \\
          &       &        &       & 10\,cm & 3\,cm & (cm) & \\
    \midrule
    --         & --         & 23.4\% & 43.8\% & 9.4\% & 0.0\% & 12.7 & 1.6\% \\
    --         & \checkmark & 37.5\% & 45.3\% & 26.6\% & 0.0\% & 11.1 & 9.4\% \\
    \checkmark & --         & 40.6\% & 43.8\% & 18.8\% & 0.0\% & 10.0 & 4.7\% \\
    \checkmark & \checkmark & \textbf{48.4\%} & \textbf{51.6\%} & \textbf{28.1\%} & \textbf{4.7\%} & \textbf{7.7} & \textbf{25.0\%} \\
    \bottomrule
  \end{tabular}
\end{table}

\subsection{Ablation study}\label{sec:exp-ablation}

\textbf{Contribution of each stage.}
Both scene anchoring and candidate verification contribute on the confirmation set (\cref{tab:main}): anchoring increases faithful success for the start replay from 12.9\% to 22.3\%, and verification over nine candidates further increases it to 33.5\%.
Returning the first candidate that succeeds in simulation achieves 30.8\%, and ranking candidates by the deviation $d$ adds 2.7 points.

\textbf{Anchoring components.}
On the confirmation set, anchoring reduces the median object center error along the camera ray from 8.6 to 4.1 cm, while the transverse error increases from 2.2 to 3.7 cm; the improvement is concentrated in depth.
In \cref{tab:ablation}, we vary the focal factor and rigid attachment separately on the development set.
Faithful success is 9.4\% with neither component, 26.6\% with rigid attachment alone, 18.8\% with the focal factor alone, and 28.1\% with both; success at 3 cm reaches 4.7\% only when both are present.
Compared with rigid attachment alone, the full combination reduces the returned replay position error on 46 clips and increases it on 16.

The focal factor alone reduces the object center error before contact from 60.6 to 45.5 mm and also reduces this error when rigid attachment is enabled.
A separate silhouette ablation increases the fraction of clips whose object center is within 10 cm of ground truth from 60.9\%, using focal depth scaling alone, to 76.6\% (see supp.).
Without the silhouette step, the full method's executable success falls from 51.6\% to 43.8\% and its faithful success from 28.1\% to 23.4\%.
Rigid attachment acts on the motion after contact, constraining the object to move with the hand.

On the confirmation set, removing the focal factor reduces faithful success from 33.5\% to 21.0\% (35 losses, 7 gains), while executable success changes from 42.9\% to 41.5\%, consistent with the focal perturbations of \cref{sec:mechanism}.
With the nominal focal length from the datasheet (vertical field of view, full sensor height), \ours reaches 34.4\% (15 gains, 13 losses against the fitted factor; $p = 0.85$).

\textbf{Verification versus optimization.}
We compare allocating the replay budget to candidate verification with using it for iterative optimization.
Inspired by the optimizer used in OmniHOI~\cite{omnihoi}, we construct a separable CMA-ES~\cite{cmaes} baseline that optimizes a rigid hand offset relative to the object and a finger-closure gain.
It minimizes the same deviation $d$ (\cref{eq:deviation}) and uses the same anchored scene and executor.
Each optimizer sample invokes one replay, so the budgets are matched in executor calls.
With nine replays, verification achieves 33.5\% faithful success on the confirmation set and 28.1\% on the development set, compared with 28.6\% and 17.2\% for optimization.
With 36 replays, optimization reaches 33.0\% and 29.7\%: on the confirmation set, verification reaches with nine replays what the iterated optimizer reaches with 36.
On the development set, verification simulates a median of 2,080 rollout equivalents per clip, against 5,204 and 19,535 for optimization with nine and 36 replays (47, 80, and 322 hours in total).
On the confirmation set, optimization with 36 replays achieves higher executable success than verification (54.0\% versus 42.9\%), while faithful success is 33.0\% versus 33.5\%.
Better execution against the reconstruction need not improve agreement with ground truth.

\begin{table}[t]
  \caption{Controlled errors added to the ground-truth scene (development set, $n = 64$). Succ.: simulation success; Exec.: executable; ADD: median distance of the object from its true pose.}
  \label{tab:perturbation}
  \centering
  \footnotesize
  \setlength{\tabcolsep}{3.5pt}
  \begin{tabular}{@{}lccccc@{}}
    \toprule
    Error added & Succ. & Exec. & \multicolumn{2}{c}{Faithful} & ADD \\
                &       &       & 10\,cm & 3\,cm & (mm) \\
    \midrule
    none                    & 64.1\% & 53.1\% & 53.1\% & 21.9\% & 38.8 \\
    \midrule
    focal, $s=0.92$         & 68.8\% & 57.8\% & 57.8\% & 0.0\% & 66.9 \\
    focal, $s=1.08$         & 73.4\% & 67.2\% & 64.1\% & 0.0\% & 83.6 \\
    focal, $s=1.16$         & 75.0\% & 71.9\% & 1.6\% & 0.0\% & 135.5 \\
    depth, $+5$\,cm         & 65.6\% & 54.7\% & 54.7\% & 0.0\% & 73.7 \\
    depth, $+10$\,cm        & 68.8\% & 56.3\% & 6.3\% & 0.0\% & 121.8 \\
    depth, $+20$\,cm        & 71.9\% & 57.8\% & 0.0\% & 0.0\% & 217.2 \\
    \midrule
    relative, 4\,cm         & 62.5\% & 53.1\% & 53.1\% & 15.6\% & 40.7 \\
    relative, $10^\circ$    & 67.2\% & 57.8\% & 57.8\% & 17.2\% & 38.9 \\
    relative, $20^\circ$    & 56.3\% & 42.2\% & 42.2\% & 14.1\% & 42.8 \\
    \bottomrule
  \end{tabular}
\end{table}

\subsection{Analysis of executable and faithful replay}\label{sec:mechanism}

\textbf{Controlled perturbations.}
To examine which reconstruction errors are reflected in simulated execution, we start from the true scenes of the 64 development clips and introduce one error at a time, with one replay per clip.
Focal perturbations scale the depths of the hand and object along their camera rays by $s$; depth perturbations translate both along the viewing ray; relative-pose perturbations translate the hand relative to the object or rotate it about the wrist.

\begin{figure}[t]
  \centering
  \includegraphics[width=\linewidth]{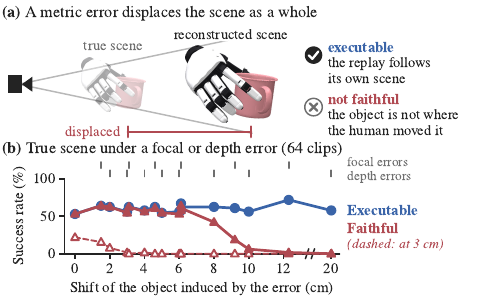}
  \caption{Simulated execution does not expose a metric error. (a) A focal or depth error displaces the reconstructed scene as a whole (schematic). (b) Development set, true scene under focal and depth errors of growing size: executable replays do not fall while faithful replays are lost as the error grows.}
  \label{fig:mechanism}
\end{figure}

\textbf{Focal and depth errors.}
As shown in \cref{tab:perturbation}, executable success is 53.1\% without perturbation and ranges from 54.7\% to 71.9\% under focal and depth perturbations.
Faithful success instead falls to at most 6.3\% under a focal error of 16\% or a depth error of 10 cm.
A finer sweep gives faithful success rates of 42.2\% and 18.8\% at induced object shifts of 8 and 9.2 cm, respectively (\cref{fig:mechanism}).
These perturbations displace the hand and object together while approximately preserving their relative configuration.
Consequently, a replay can remain executable in the displaced scene while failing to reproduce the true object trajectory.

\textbf{Relative-pose errors.}
These perturbations change the grasp configuration while retaining the ground-truth object trajectory.
Hand translations of up to 4 cm and a rotation of $10^\circ$ keep executable success within five percentage points of the unperturbed result, and a rotation of $20^\circ$ reduces it from 53.1\% to 42.2\%.
Because execution is evaluated against the ground-truth object reference in this setting, executable and faithful success coincide: when such an error matters, execution exposes it.

\textbf{Additional hands and dataset.}
We repeat the perturbation analysis with the Shadow Dexterous Hand, Sharpa Wave~\cite{menagerie}, Wuji hand~\cite{wujihand}, and Aero Hand Open~\cite{aerohand,menagerie}, and on 60 HO-Cap clips~\cite{hocap} using the XHand~\cite{xhand}, with the same executor and criteria.
Under a focal error of 16\%, executable success ranges from 18.8\% to 64.1\%, compared with 20.0\% to 67.2\% without perturbation, while faithful success falls to at most 3.1\% (see supp.).
The separation between executable and faithful replay thus holds across five robot hand models and two datasets.

\textbf{Agreement with reconstructed motion.}
Agreement with the reconstructed motion is evidence of faithfulness when the scene is metrically accurate.
For scenes within the tolerance, deviation from the reconstructed object trajectory correlates with deviation from ground truth (Spearman $\rho = 0.59$); outside the tolerance, the correlation is $-0.27$ and its 95\% confidence interval includes zero.

\textbf{Effect of evaluation alignment.}
Following the alignment conventions of related work~\cite{omnihoi}, we also evaluate replays after first-frame or rigid alignment.
\ours achieves 37.5\% and 33.9\% faithful success under these conventions, compared with 21.0\% and 19.2\% for the learned-prior baseline; the corresponding rates without alignment are 33.5\% and 16.5\%.
Under the success rule of OmniHOI, which has no lift-and-hold condition, they reach 39.7\% and 23.7\%.
Rigid alignment also raises faithful success at 3 cm for \ours from 2.7\% to 14.7\%, as it removes a constant scene offset.

\textbf{Why faithfulness matters.}
Tasks that demand precise alignment with the scene, such as surgery, assembly, tool use, or handover, need replays that are faithful, not only executable.
We therefore execute the returned robot commands in the true development scenes, both directly and after registration to the initial object pose.
Over the replays of the learned-prior baseline and \ours with one or nine candidates, faithful replays satisfy the faithful criterion after registration in 43.9\% of 41 cases, and executable but unfaithful replays in 7.4\% of 68 (26.8\% and 8.8\% without registration).
Faithful replays thus transfer to the true scene far more often than replays that are only executable, before and after registration (see supp.).

\textbf{Failure modes.}
With true scenes, the same verification procedure achieves 90.6\% faithful and executable success (\cref{tab:main}), so the remaining gap lies in reconstruction.
Of the 46 development clips without a faithful replay, 33 have an anchored scene outside the tolerance (18 in rotation, six in position, and nine in both; \cref{fig:qualitative}, bottom), and 13 have a scene within it.
Among the 33 anchored scenes outside tolerance, 27 violate the rotation criterion in \cref{sec:setting}.
Replacing the object rotation before contact with ground truth increases faithful success for the start replay from 12.5\% to 29.7\%, while replacing translation alone increases it to 17.2\%.
Object orientation is thus the main remaining source of error.

\section{Conclusion}\label{sec:conclusion}

We introduced \ours, a framework for faithful dexterous robot replay from monocular RGB videos without policy training.
The first stage anchors scene scale and depth using image geometry and the object mesh, while the second selects grasps through simulated execution.
Controlled perturbations show that simulated execution alone does not expose errors in focal length and depth.
On 224 confirmation clips, \ours raises faithful success from 16.5\% to 33.5\% over a learned scene prior with the same nine candidates, and matches an iterative optimizer that uses 36 replays.

\textbf{Discussion and limitations.}
On the development set, most clips without a faithful replay have an anchored scene outside the tolerance, chiefly in the orientation of the object, which monocular tracking leaves ambiguous; the remaining clips have a scene within the tolerance.
Future work will add evidence for the object orientation beyond the silhouette, improve grasp transfer to the robot hand, and extend replay verification to further robot hands, toward turning in-the-wild videos into faithful, physically executable replays in simulation and on real robots.

{
    \small
    \bibliographystyle{ieeenat_fullname}
    \bibliography{refs}
}

\clearpage
\maketitlesupplementary

\renewcommand{\thesection}{\Alph{section}}
\renewcommand{\thetable}{S\arabic{table}}
\renewcommand{\thefigure}{S\arabic{figure}}
\renewcommand{\theequation}{S\arabic{equation}}
\renewcommand{\theHsection}{supp.\Alph{section}}
\renewcommand{\theHsubsection}{supp.\Alph{section}.\arabic{subsection}}
\renewcommand{\theHtable}{supp.\arabic{table}}
\renewcommand{\theHfigure}{supp.\arabic{figure}}
\renewcommand{\theHequation}{supp.\arabic{equation}}
\setcounter{section}{0}
\setcounter{table}{0}
\setcounter{figure}{0}
\setcounter{equation}{0}

This supplementary material details metric anchoring and replay verification (\cref{sec:supp-method}), analyzes the two stages (\cref{sec:supp-analysis}), and extends the experiments to estimated inputs, other robot hands and a second dataset (\cref{sec:supp-extension}).
It then compares \ours with existing methods (\cref{sec:supp-baselines}), uses its replays as robot commands and as demonstrations (\cref{sec:supp-use}), and lists the settings (\cref{sec:supp-settings}).
Citation numbers refer to the reference list of the paper.

\section{Additional Details on the Method}\label{sec:supp-method}

\subsection{Metric Anchoring}

\begin{figure*}[t]
  \centering
  \includegraphics[width=\linewidth]{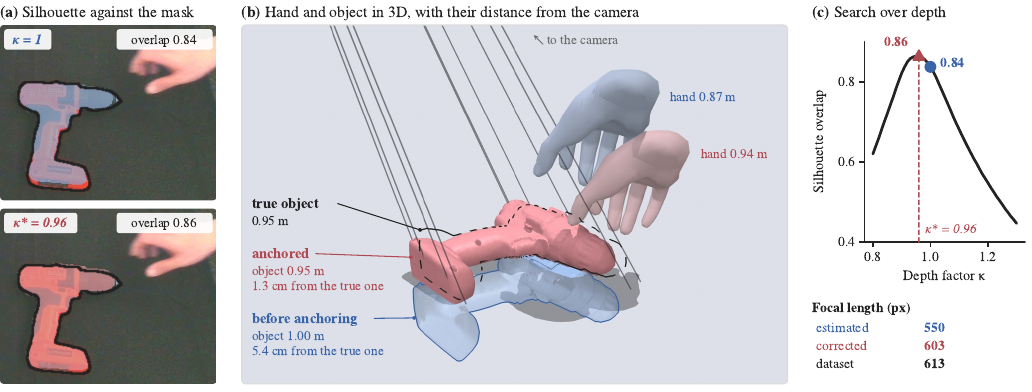}
  \caption{\textbf{Metric anchoring on a development clip.} (a) Silhouette of the object model against the object mask at the depth factor 1 and at the selected factor. (b) The contact frame in 3D with the distances from the camera, before anchoring (blue) and anchored (rose); the dashed outline is the true object. (c) The silhouette overlap over the depth factor.}
  \label{fig:supp-depth}
\end{figure*}

In \cref{fig:supp-depth}, anchoring moves the object from 1.00 m to 0.95 m from the camera, the distance of the true object, and the hand from 0.87 m to 0.94 m.
Over the development set, the focal factor lowers the error of the object center before contact on 55 of the 64 clips.

\begin{figure*}[t]
  \centering
  \includegraphics[width=\linewidth]{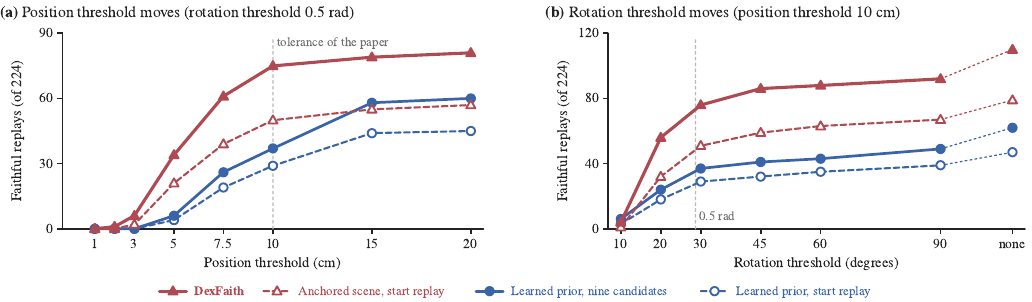}
  \caption{\textbf{Faithful replays on the confirmation set over the tolerance} (224 clips). One threshold moves and the other stays at its value of the paper: (a) position, (b) rotation; ``none'' drops the rotation condition.}
  \label{fig:supp-thresholds}
\end{figure*}

\subsection{Replay Verification}

Replay verification selects one discrete variable, the grasp $g = (T, \boldsymbol{\lambda})$: a wrist pose $T \in \mathrm{SE}(3)$ of the robot hand at contact onset and the closures $\boldsymbol{\lambda} \in [0,1]^5$ of its fingers.
The samples that the paper retains, with the thumb and at least two other fingers on the object, form the feasible set $\mathcal{F}$, ranked by
\begin{equation}
  Q_w(g) = \mathbf{1}\!\left[ \epsilon(g) > 0 \right] + A(g) + w\,P(g) ,
  \label{eq:supp-quality}
\end{equation}
where $\epsilon$ is the force-closure quality of the contacts, $A \in [0,1]$ an antipodal score, and $P = 1$ if the finger pair of the human grasp is in contact.
Beside the reconstructed grasp $c_0$, the candidates are $c_1 = \argmax_{\mathcal{F}} Q_{0.5}$, $c_2 = \argmax_{\mathcal{F}} Q_0$ and, in the order of $Q_{0.5}$, up to six further samples that differ from every accepted one in their contact fingers, by 15 mm or by $15^\circ$.
Among the replays of the candidates, the method returns one by the selection rule of the paper (\cref{sec:verification}).
On the confirmation set, ranking the simulation successes by the agreement of their planned contacts with those of the human in place of this rule yields 65 faithful replays, against 75 (\cref{tab:supp-stats}).

\section{Analysis of Metric Anchoring and Replay Verification}\label{sec:supp-analysis}

\begin{table}[t]
  \caption{Faithful replays on the confirmation set (224 clips; \ours: 75). Gained, lost: clips with a faithful replay only with \ours and only with the compared arm.}
  \label{tab:supp-stats}
  \centering
  \small\renewcommand{\arraystretch}{1.0}
  \setlength{\tabcolsep}{3.5pt}
  \begin{tabular}{@{}lccc@{}}
    \toprule
    Compared arm & Faithful & Gained & Lost \\
    \midrule
    Learned prior, start replay (primary) & 29 & 53 & 7 \\
    Learned prior, nine candidates (primary) & 37 & 48 & 10 \\
    \midrule
    Optimizer, nine replays & 64 & 24 & 13 \\
    Optimizer, 36 replays & 74 & 16 & 15 \\
    First simulation success & 69 & 9 & 3 \\
    Human-contact ranking & 65 & 15 & 5 \\
    \midrule
    Focal factor alone & 50 & 37 & 12 \\
    Rigid attachment alone ($c_f = 1$) & 47 & 35 & 7 \\
    Datasheet focal length & 77 & 13 & 15 \\
    Focal length from video (\cref{sec:supp-extension}) & 72 & 14 & 11 \\
    Scale from the hand & 51 & 36 & 12 \\
    \midrule
    SPIDER, learned-prior scene & 1 & 74 & 0 \\
    SPIDER, anchored scene & 7 & 69 & 1 \\
    Retargeting, learned-prior scene & 0 & 75 & 0 \\
    Retargeting, anchored scene & 1 & 74 & 0 \\
    \bottomrule
  \end{tabular}
\end{table}

\subsection{Ablation Study}

On the confirmation set, both components of \cref{tab:ablation} of the paper add faithful replays, alone and together: with nine candidates, 26 clips have a faithful replay with neither component, 47 with the rigid attachment alone, 50 with the focal factor alone and 75 with both (each component alone: \cref{tab:supp-stats}).

With the silhouette step switched off and the depth scaled by the focal factor alone, the object center is within 10 cm of the true one on 39 of the 64 development clips; with the step, on 49.

\subsection{Metric Scale from the Hand}

Do as I Do and DexMan take the metric scale from the reconstructed hand~\cite{doasido,dexman}.
In place of the focal factor and the silhouette depth, we scale the object trajectory about the camera center by one factor per clip that minimizes the distance between the object surface and the three nearest fingertip pads of the reconstructed hand after contact.
On the confirmation set, this scale gives 89 executable and 51 faithful replays, against 96 and 75 with \ours (paired counts: \cref{tab:supp-stats}).

\subsection{Comparison with Search and Sampling in Simulation}

Beside the optimizer of the paper (paired counts in \cref{tab:supp-stats}), we compare the nine candidates with candidates sampled in simulation.
On the 64 development clips, we replace $c_1, \dots, c_8$ by uniform draws of a wrist offset and a finger-bend gain around $c_0$, or by three rounds of three replays, the first with $c_0$, re-centered on the best replay so far.
The uniform draws give 14.0 faithful replays and the three rounds 14.7 (means of three runs), against 18 with the nine candidates.
A pick by the executable flag returns the true depth or focal length no more often than chance. With the true scene of each development clip and three copies at depths off by 5, 10 and 20 cm, each replayed once, a pick among the executable ones returns the true one with probability 0.23 on average over the clips (0.18 for four focal factors; chance 0.25).

\subsection{Tolerance}

\ours has more faithful replays than the learned-prior baseline with the same nine candidates at every position threshold from 2 cm and at every rotation threshold from 20 degrees (\cref{fig:supp-thresholds}); without a rotation condition it has 110 faithful replays against 62.

\section{Extension to Other Inputs, Hands and Data}\label{sec:supp-extension}

\subsection{Camera Intrinsics}

On the confirmation set and with everything else unchanged, \ours has 75 faithful replays with the fitted focal factor, 77 with the nominal focal length of the datasheet, and 72 with one focal length for all clips estimated from video (\cref{tab:supp-stats}).
The estimate is the pooled output of a released single-image estimator~\cite{geocalib} on the frames of 29 development clips; the estimator was chosen among ten on those clips against their dataset focal length.

\subsection{Generated Object Mesh}

We replace the known object model by a mesh that SAM 3D~\cite{sam3d} generates from the video.
A generated mesh has its own frame, so this section, as \cref{tab:premise} of the paper, compares the object rotation after the replayed and the true trajectory are aligned at the first frame; the position remains absolute.

On the 224 confirmation clips, with the generated mesh sized by the reconstructed hand at contact and the one focal length estimated from video, 84 clips have a faithful replay and 79 an executable one, against 94 and 96 with the known model and the fitted factor.
At the generated size of the mesh, 68 clips have a faithful replay and 76 an executable one; with the hand and the monocular depth setting the size together, 84 and 87.

\subsection{Other Robot Hands}

\begin{table}[t]
  \caption{Focal-length perturbation on five robot hand models (development set, 64 clips, true scene, start replay). Succ.: simulation successes.}
  \label{tab:supp-hands}
  \centering
  \small\renewcommand{\arraystretch}{1.0}
  \setlength{\tabcolsep}{5pt}
  \begin{tabular}{@{}llccc@{}}
    \toprule
    Hand & Focal length & Succ. & Exec. & Faithful \\
    \midrule
    XHand & true          & 41 & 34 & 34 \\
    XHand & $\times 1.16$ & 48 & 46 & 1  \\
    Wuji  & true          & 26 & 17 & 17 \\
    Wuji  & $\times 1.16$ & 17 & 12 & 1  \\
    Aero  & true          & 31 & 21 & 21 \\
    Aero  & $\times 1.16$ & 34 & 28 & 2  \\
    Sharpa & true          & 48 & 43 & 43 \\
    Sharpa & $\times 1.16$ & 44 & 41 & 1  \\
    Shadow & true          & 47 & 39 & 39 \\
    Shadow & $\times 1.16$ & 39 & 36 & 0  \\
    \bottomrule
  \end{tabular}
\end{table}
\begin{table*}[t]
  \caption{Baselines and existing methods as run.}
  \label{tab:supp-baselines}
  \centering
  \small
  \setlength{\tabcolsep}{4pt}
  \renewcommand{\arraystretch}{1.05}%
  \begin{tabular}{@{}lp{0.30\linewidth}p{0.46\linewidth}@{}}
    \toprule
    Method & Scene & Configuration \\
    \midrule
    Learned-prior baseline & reconstruction corrected by the learned prior of the paper, trained on DexYCB in five folds grouped by subject & models, candidates, executor and selection of \ours \\
    Optimizer & anchored scene & separable CMA-ES~\cite{cmaes}, population 8, on the deviation $d$ (\cref{eq:deviation} of the paper); 9 or 36 replays, the start replay included \\
    SPIDER~\cite{spider} & scene of the reconstruction models, learned-prior scene, anchored scene, true scene & released code, configuration of its DexYCB tasks, whole clip without the synthetic lift of its benchmark \\
    ManipTrans~\cite{maniptrans} & true scene with the motion capture of the dataset; anchored scene & released hand and imitators, one policy per clip to its own early stop; hand track low-pass filtered and resampled to 60\,Hz; fingertip references from the fingertip joints (release: surface vertices) \\
    Kinematic retargeting~\cite{anyteleop} & learned-prior scene, anchored scene & dex-retargeting to the 12 joints, wrist from the scene, open loop in the same simulator \\
    VideoManip~\cite{videomanip} & reconstruction of its released code, on our table plane & the same retargeting \\
    Do as I Do~\cite{doasido,doasidocode} & its own object mesh and camera, from the video & released code and configuration; first frame as reference and hand side from the dataset, by one rule for all clips; scored on object tracking, rotation after first-frame alignment. On the 11 clips of the paper: object prompt from our reconstruction; hand silhouette of its recovered hand mesh where its hand mask is empty \\
    Do as I Do, 64 clips & the same, with the object mesh generated from the object mask of our reconstruction & hand prompted by text, as released, or by five keypoints of our hand detector, at the reference frame or at the nearest frame with keypoints (four settings, fixed on 29 of the clips without ground truth); a clip without a valid layout counts as a failure \\
    \bottomrule
  \end{tabular}
\end{table*}

With a focal length that is 16\% too long, most simulation successes are executable on each of the four further hands of the paper, and at most two of them are faithful (\cref{tab:supp-hands}; the perturbation of \cref{sec:mechanism} of the paper, on the true scene).
On the scene anchored from the video, with verification over nine candidates and nothing re-tuned for the hand, the Sharpa hand goes from 19 executable and 14 faithful start replays on the 64 development clips to 30 and 20.
\subsection{A Second Dataset}

On 60 clips of HO-Cap~\cite{hocap}, with the true scene, the start replay and the same executor and scoring, a focal-length error of 16\% or a depth offset of 10 cm or more leaves the replays executable and at most one of them faithful (under the focal error, 18 executable and 1 faithful).

Without an error, verification over candidates raises the faithful replays on these clips from 12 with the start replay to 34 with nine candidates.

\section{Comparison with Existing Methods}\label{sec:supp-baselines}

\Cref{tab:supp-baselines} lists how each existing method is run on the clips of \ours, and \cref{tab:supp-samerule} the runs on the development set.

\begin{table}[t]
  \caption{Runs on the development set (64 clips): clips with an executable and with a faithful replay. $\dagger$: motion capture of hand and object as input.}
  \label{tab:supp-samerule}
  \centering
  \small\renewcommand{\arraystretch}{1.0}
  \setlength{\tabcolsep}{4pt}
  \begin{tabular}{@{}lccc@{}}
    \toprule
    Run & Exec. & Faithful & At 3\,cm \\
    \midrule
    \ours                                & 33 & 18 & 3 \\
    \ours, estimated focal (\cref{sec:supp-extension}) & 26 & 20 & 2 \\
    \midrule
    VideoManip~\cite{videomanip}         & 0  & 0  & 0 \\
    SPIDER~\cite{spider}, anchored scene & 6  & 3  & 0 \\
    SPIDER~\cite{spider}, true scene$^\dagger$, one run & 3 & 3 & 2 \\
    ManipTrans~\cite{maniptrans}, true scene$^\dagger$ & 16 & 16 & 16 \\
    ManipTrans~\cite{maniptrans}, anchored scene & 1 & 0 & 0 \\
    \bottomrule
  \end{tabular}
\end{table}
\begin{table}[!t]
  \caption{Policies trained on replays as demonstrations (222 confirmation clips; mean over three policy seeds of the share of 20 closed-loop rollouts in the true scene; a clip without demonstrations counts as zero). Clips: clips with demonstrations; Task: task completion; Lift: lift and hold; Faithful: the rule of the paper against the true trajectory moved with the perturbed start. BC-RNN is an additional learner. Bottom: differences in task completion, \ours{} minus the learned prior, in percentage points with 95\% intervals.}
  \label{tab:supp-policy}
  \centering
  \small
  \setlength{\tabcolsep}{3.5pt}
  \renewcommand{\arraystretch}{1.0}%
  \begin{tabular}{@{}lccccc@{}}
    \toprule
    Demonstrations & Clips & Task & Lift & \multicolumn{2}{c}{Faithful} \\
    from           &       &      &      & 10\,cm & 3\,cm \\
    \midrule
    \multicolumn{6}{@{}l}{\emph{BC}} \\
    Learned prior, 1  &  75 & 0.33\% & 4.78\% & 3.09\% & 0.06\% \\
    Learned prior, 9  &  94 & 0.45\% & 6.55\% & 3.87\% & 0.06\% \\
    \ours             & 115 & 1.89\% & 9.71\% & 6.40\% & 0.89\% \\
    True scene        & 133 & 16.50\% & 38.88\% & 36.13\% & 13.76\% \\
    \multicolumn{6}{@{}l}{\emph{ACT}} \\
    Learned prior, 1  &  75 & 0.83\% & 6.13\% & 3.57\% & 0.02\% \\
    Learned prior, 9  &  94 & 1.64\% & 10.07\% & 5.42\% & 0.11\% \\
    \ours             & 115 & 5.23\% & 21.19\% & 13.63\% & 3.24\% \\
    True scene        & 133 & 13.23\% & 32.68\% & 25.94\% & 8.54\% \\
    \multicolumn{6}{@{}l}{\emph{Diffusion Policy}} \\
    Learned prior, 1  &  75 & 0.49\% & 4.25\% & 2.42\% & 0.01\% \\
    Learned prior, 9  &  94 & 0.77\% & 5.73\% & 3.41\% & 0.01\% \\
    \ours             & 115 & 2.85\% & 13.48\% & 8.19\% & 1.10\% \\
    True scene        & 133 & 11.29\% & 28.74\% & 22.51\% & 7.04\% \\
    \midrule
    \multicolumn{6}{@{}l}{\emph{BC-RNN}} \\
    Learned prior, 1  &  75 & 0.38\% & 3.74\% & 1.79\% & 0.00\% \\
    Learned prior, 9  &  94 & 0.95\% & 6.10\% & 3.10\% & 0.02\% \\
    \ours             & 115 & 2.88\% & 8.84\% & 4.55\% & 0.51\% \\
    True scene        & 133 & 6.85\% & 20.04\% & 11.72\% & 3.53\% \\
    \bottomrule
  \end{tabular}

  \vspace{3pt}
  \begin{tabular}{@{}lcc@{}}
    \toprule
    \ours{} minus & Learned prior, 1 & Learned prior, 9 \\
    \midrule
    BC               & 1.56 (0.43, 3.00) & 1.44 (0.29, 2.91) \\
    ACT              & 4.40 (2.25, 6.79) & 3.59 (1.12, 6.26) \\
    Diffusion Policy & 2.36 (0.86, 4.17) & 2.08 (0.38, 4.00) \\
    \midrule
    BC-RNN           & 2.50 (1.02, 4.26) & 1.92 (0.26, 3.83) \\
    \bottomrule
  \end{tabular}
\end{table}

\textbf{Metric anchoring as input.}
On the confirmation set, SPIDER with the anchored scene gains 6 faithful replays over SPIDER with the learned-prior scene and loses none.

\textbf{Replay verification on another reconstruction.}
On the reconstruction of VideoManip of the 64 development clips, with the table plane fitted to its depth, the candidates and the verification of \ours raise the executable replays from 2 with the start replay to 16 with nine candidates, and the faithful ones from 0 to 4.
Kinematic retargeting on this reconstruction gives no executable replay (\cref{tab:supp-samerule}).

\textbf{Faithful replays of a second pipeline.}
Beside the 11 clips of the paper, Do as I Do runs on the 64 development clips in four settings of its hand segmentation (\cref{tab:supp-baselines}).
In the setting in which it completes most often (keypoints at the frame nearest to the reference frame), Do as I Do returns a trajectory on 50 clips.
Of these, 47 replays pass the rule of its release, which compares the replay with its own reconstruction; 11 of them are faithful and 36 are not.
Under the first-frame rule, by which these replays are scored, \ours is faithful on 24 of the 64 clips, and no replay of Do as I Do is faithful at 3 cm in any of the four settings.

\textbf{Motion capture as input.}
On the true scenes of the development clips, the nine candidates and the verification of \ours give a faithful replay on 58 of the 64 clips, and on 30 at 3 cm; ManipTrans, trained on the same scenes from the motion capture of the dataset (\cref{tab:supp-baselines}), has one on 16.
Its own success flag holds on 21 clips, and its replay is executable on 16 clips and faithful on the same 16, at 10 cm and at 3 cm.
\Cref{tab:supp-samerule} lists ManipTrans in its stronger configuration, with the reference track low-pass filtered; with the track resampled only, its replay is faithful on 5 clips, the 7.8\% of the paper.
On the scene anchored from the video, \ours has 33 executable and 18 faithful replays on the 64 clips, and ManipTrans, in the configuration with the filter, 1 and none.

\section{Execution in the True Scene and Policy Learning}\label{sec:supp-use}

\subsection{Execution of the Returned Commands in the True Scene}

The commands of a faithful replay give a faithful replay in the true scene more often than those of a replay that is only executable.
Executed in the true scene of the clip as in the paper, they do so in 18 of 41 cases after registration to the true start pose of the object and in 11 of 41 as they are, against 5 of 68 and 6 of 68 for the replays that are only executable (pooled over the learned-prior baseline and \ours, each with one and with nine candidates).
After registration, the commands of \ours with nine candidates give a faithful replay on 10 clips and those of the start replay of the learned-prior baseline on 2.

\subsection{Policy Learning from the Replays}

On the confirmation clips, policies trained on the replays of \ours complete the task more often than policies trained on the replays of the learned-prior baseline: the differences in task completion, against its start replay and against its nine candidates, are positive for the three learners, behavior cloning (BC), Action Chunking with Transformers (ACT) and Diffusion Policy, with 95\% intervals that exclude zero (\cref{tab:supp-policy}, bottom).
The replays, obtained without policy training, serve as demonstrations.
One policy is trained per clip and tested on the same clip, for each of four sources of demonstrations: the start replay of the learned-prior baseline, that baseline with nine candidates, \ours, and, as a reference with privileged input, the start replay on the true scene.
A source yields demonstrations for a clip when its replay and 50 further executions of it under perturbed object starts are simulation successes in its own scene; \ours does so on 115 clips, the baseline on 75 with its start replay and on 94 with nine candidates.
No ground truth enters the selection of the demonstrations or the policy training of the first three sources.
A recurrent behavior-cloning policy (BC-RNN) is an additional learner; the hyperparameters are the same for every source.
Each policy is run closed loop 20 times in the true scene of its clip, registered to the true start pose of the object, under the same start perturbations for every source and learner.
A rollout completes the task when, at the last frame, the object is within 10 cm and 0.5 rad of the final pose of the true trajectory, moved with the perturbed start, and the lift-and-hold clause (\cref{sec:supp-settings}) holds.
The study covers 222 of the 224 confirmation clips, those with a usable true scene, a rule set before any policy was evaluated.
Differences are given with 95\% intervals from a paired bootstrap over clips.

\section{Simulation and Evaluation Settings}\label{sec:supp-settings}

The replays of the learned-prior baseline, of \ours and of the optimizer use the same simulation settings, executor and limits on the attempts of one replay.
They run in MuJoCo 3.14 with a time step of 1/960 s, on a floating hand with 12 position-controlled joints; the wrist is pulled to its target by a spring-damper force and torque, bounded by 20 N and 2 N m.
A simulation success is defined as in the paper (\cref{sec:verification}), with a penetration of at most 5 mm and these wrist bounds.
The contact check requires that the replay runs to its end in a stable simulation, with hand penetration into the object or the table of at most 5 mm at every simulation step.
The lift-and-hold check applies when the reference lifts the object by 3 cm or more: the replay must reach half of the reference's rise and keep the object 1 cm above its start on every frame on which the reference holds it above 3 cm; a success rule for replays of motion-capture demonstrations likewise requires half of the demonstrated lift~\cite{card}.
The focal factor is $c_f = 1.083$, fitted on the 64 development clips; on the development set, the factor of a clip is fitted on the other half of the clips.

Anchoring yields a scene on 222 of the 224 confirmation clips; on the other two \ours replays the scene of the baseline, and it has 74 faithful replays with these two counted as failures.

\end{document}